%% file: root.tex
\pdfoutput=1
\RequirePackage{fix-cm}
\documentclass{article}

\PassOptionsToPackage{numbers}{natbib}
\PassOptionsToPackage{sort}{natbib}
\usepackage{paper}
\usepackage[utf8]{inputenc}
\usepackage[T1]{fontenc}
\usepackage{hyperref}
\usepackage{url}
\usepackage{booktabs}
\usepackage{amsfonts}
\usepackage{amssymb}
\usepackage{nicefrac}
\usepackage{microtype}
\usepackage{xcolor}
\usepackage{tikz}
\usetikzlibrary{positioning,fit,arrows.meta}
\usepackage{comment}
\usepackage{float}

\definecolor{facblue}{RGB}{25,113,194}
\definecolor{facgreen}{RGB}{43,138,62}
\definecolor{facpurple}{RGB}{95,61,196}
\definecolor{facorange}{RGB}{217,72,15}
\definecolor{facyellow}{RGB}{230,119,0}
\definecolor{facred}{RGB}{201,42,42}
\usepackage{graphicx}
\usepackage{amsmath}
\usepackage{subcaption}
\usepackage{xspace}
\usepackage{booktabs, tabularx}
\usepackage{pifont}
\usepackage{colortbl}

\usepackage{tikz}
\usetikzlibrary{arrows.meta}
\definecolor{ggink}{HTML}{11142B}
\definecolor{ggmuted}{HTML}{5A5F75}
\definecolor{ggsurface}{HTML}{F4F5F7}
\definecolor{ggrule}{HTML}{E3E5EB}
\definecolor{ggdash}{HTML}{9AA0B8}
\definecolor{ggblue}{HTML}{2F6FE4}
\definecolor{ggviolet}{HTML}{7C5CE6}
\definecolor{ggorange}{HTML}{DB6A33}

\newcommand{\ggmono}{\fontencoding{T1}\fontfamily{plxMono-TLF}\fontseries{medium}\selectfont}

\tikzset{
  ggkbd/.style={fill=white,draw=ggdash,line width=.4pt,rounded corners=1.4pt,inner xsep=2.4pt,inner ysep=.35pt,
    text=ggink,font=\ggmono\fontseries{sb}\fontsize{5.4}{6.2}\selectfont,
    preaction={draw=ggdash,fill=ggdash,transform canvas={yshift=-.55pt}}},
}

\newcommand{\benchname}{GG Agents\xspace}

\title{Evaluating Real-Time Generalist Gaming Agents Across a Massive Number of Games}

\author{
Benedikt Schink$^{*\spadesuit\heartsuit}$,
Matin Urdu$^{*\spadesuit\diamondsuit}$,
Arian Urdu$^{*\spadesuit\heartsuit}$,\\
Wayne Chi$^{\clubsuit}$, 
Stephanie Milani$^{\triangle}$,
Chengshuai Shi$^{\spadesuit}$,\\
Fei Fang$^{\clubsuit}$,
Chi Jin$^{\spadesuit}$, 
Karthik Narasimhan$^{\spadesuit}$,
Kiran Vodrahalli$^{\bullet}$,\\
Seth Karten$^{\spadesuit}$
\\[1em]
\small{$\spadesuit$\,Princeton \quad
$\heartsuit$\,University of Hamburg \quad
$\diamondsuit$\,ETH Zurich} \\
\small{$\clubsuit$\,CMU \quad
$\triangle$\,JHU / NYU \quad
$\bullet$\,Google DeepMind}
\\[0.3em]
\small{$^{*}$\,Equal contribution}
}
\makeatletter
\renewcommand{\@maketitle}{%
  \vbox{%
    \hsize\textwidth
    \linewidth\hsize
    \vskip 0.1in
    \@toptitlebar
    \centering
    {\LARGE\bf \@title\par}
    \@bottomtitlebar
    \def\And{%
      \end{tabular}\hfil\linebreak[0]\hfil%
      \begin{tabular}[t]{c}\rule{\z@}{24\p@}\ignorespaces%
    }
    \def\AND{%
      \end{tabular}\hfil\linebreak[4]\hfil%
      \begin{tabular}[t]{c}\rule{\z@}{24\p@}\ignorespaces%
    }
    \begin{tabular}[t]{c}\rule{\z@}{24\p@}\@author\end{tabular}%
    \vskip 0.3in \@minus 0.1in
  }
}
\makeatother

\begin{document}

\maketitle

\input{sections/abstract}

\input{sections/introduction}

\input{sections/benchmark}

\input{sections/results}

\input{sections/related_work}

\input{sections/summary}

\section*{Author Contributions}
Author order is last name alphabetical by contribution type. Benedikt Schink, Matin Urdu, and Arian Urdu were individual contributors. Wayne Chi, Stephanie Milani, and Chengshuai Shi were core contributors. Fei Fang, Chi Jin, Karthik Narasimhan, and Kiran Vodrahalli served on the advisory board. Seth Karten was the project lead.

\section*{Acknowledgments}
We thank Wenzhe Li, Jake Grigsby, Yuke Zhu, and Alex L. Zhang for early conversations regarding the benchmark. We thank Google DeepMind and Kaggle for sponsoring our work.
This material is based upon work supported by the NSF GRFP under DGE-2444107.

\clearpage
\bibliography{references}
\end{document}

%% file: sections/abstract.tex
\begin{abstract}
Agents are rapidly acquiring capabilities towards embodied, real-world tasks where they must act in real-time, leveraging past experience towards use in unfamiliar environments.
Video games provide a challenging, human-curated suite of environments.
Current gaming benchmarks use popular games, which makes the amount of overlap with frontier models' training data unclear.
We introduce \textit{Generalist Gaming Agents} (\textit{GG Agents}), a real-time continual learning benchmark consisting of 100 real-time games across more than 10 genres. 
These games were selected as the hardest games from each genre from a privately curated pool of over $10{,}000$ games whose exact identities we keep private to prevent contamination, combining broad task diversity with the hardest tasks within that diversity. 
One agent plays a sequence of real-time games given a brief description and keyboard and mouse input. 
Agents must implicitly balance real-time control and reasoning effort and leverage experience in early games to improve performance on later games, testing continual learning.
GG Agents offers support for a wide variety of model types such as VLMs, decision models, and vision-language-action models.
We find that state-of-the-art vision-language agents outperform decision models and gaming VLAs overall, with GPT-6.3 Astra and GPT-6.2 Sol significantly outperforming all other models. 
While the benchmark will remain closed source, an easier version of the benchmark is available on \href{https://generalistgaming.org/}{Kaggle}.
\end{abstract}

%% file: sections/introduction.tex
\section{Introduction}
Coding benchmarks are now well established for measuring agent reasoning, yet frontier agents also need to act in real time and learn from direct experience. Video games are a strong testbed for these abilities. More than $40$ years of human game development have produced a vast catalog of difficult, engaging interactive tasks with dense visual dynamics, unfamiliar rules and mechanics, and immediate latency penalties, offering a richer task distribution than current computer-use, robotics, or navigation suites. Despite decades of game-AI research, most strong agents remain specialists trained for a single title, such as AlphaStar for StarCraft~\citep{vinyals2019grandmaster} and Pok\'eChamp and Metamon for Pok\'emon~\citep{karten2025pok, grigsby2025human}. Generalist agents still struggle when placed in unfamiliar games~\citep{reed2022gato, bolton2025sima, magne2026nitrogen, tan2026lumine2opengeneralist}.

Real-time games are especially hard for current agents. Because the environment keeps running, longer reasoning time can result in slow responses, which carry immediate in-game costs~\citep{wen2026realtime, pan2026world}. Most game benchmarks avoid this pressure by pausing the game while the model thinks~\citep{park2025orak, ouyang2026gameworld, ying2026aigamestore, varghese2026playsuite, chi2026interactionasajudge, lin2026omnigamearena} or using turn-based games~\citep{arcagi3}, so longer inference incurs no penalty. Most existing real-time game benchmarks evaluate a single title~\citep{karten2026pokeagent, parekh2026gptnt}, a handful of author-built games~\citep{wen2026realtime}, or text descriptions of the game state instead of raw pixels~\citep{wen2026realtime, pan2026world}. Even broader suites such as ORAK~\citep{park2025orak} sample a small set of games, some of which take days or weeks to evaluate, blocking rapid agent iteration. Moreover, existing suites largely rely on popular public titles, leaving training-data contamination unclear, and several approximate progress with noisy screenshot matching or model judges~\citep{zhang2025videogamebench, varghese2026playsuite}. Most prior benchmarks also run each game in an isolated session, leaving continual learning untested. In contrast, we screen over $10{,}000$ candidates to select $100$ private, difficulty-calibrated games played sequentially with exact state-based scoring, keeping evaluation fast and inexpensive per game at $10$ minutes per episode compared with multi-day RPG benchmarks.

\begin{figure}[t]
\centering
\includegraphics[width=\textwidth]{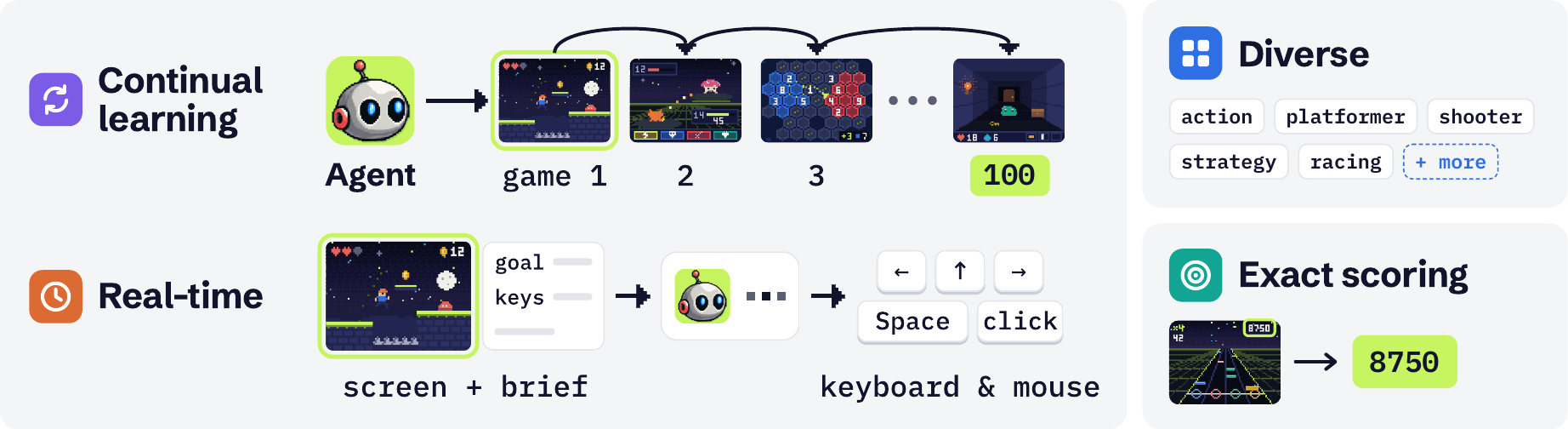}
\caption{\benchname consists of 100 curated private games. Agents play all games sequentially in real time within one session using a keyboard and mouse interface.}
\label{fig:headline}
\end{figure}

We introduce \emph{Generalist Gaming Agents} (\benchname), a benchmark of $100$ private games across more than $10$ different genres (Figure~\ref{fig:headline}). The agent plays each game for $10$ minutes using raw pixel observations, the same keyboard and mouse interface as a human player, and a short description of the game's objective and controls. It plays all $100$ games one after another in a single session, over $16$ hours of gameplay in total. Agents are ranked by Elo ratings from head-to-head comparisons of their scores on every game.

\benchname closes these gaps with four properties. First, every game runs in real time without pausing while the model thinks. We do not restrict how agents interact: inside the Prime Agent harness~\citep{karten2026prime}, a VLM can submit actions directly or write Python code at its discretion, while $10$-minute episodes keep evaluation fast and inexpensive per game compared with multi-day suites. Second, the $100$ human-made games are difficulty-calibrated across diverse genres and kept private without revealing their exact sources, limiting training-data contamination and testing genuine generalization. Third, after each game the agent can store persistent harness artifacts (memories, skills, or programs) that carry across the rest of the session, letting us measure whether experience from earlier games improves play on later games. Fourth, every score is read directly from the game's internal state, such as level reached or in-game score, rather than estimated by a model judge. To our knowledge, \benchname is the first benchmark to combine real-time play, $100$ unfamiliar human-made games, exact state-based scoring, and single-session continual learning.

We evaluate frontier models across three model families: vision-language models (VLMs), decision models, and gaming vision-language-action models (VLAs). GPT-6.3 Astra ranks first, but reaches only about a quarter of the reference score on average, so the benchmark is far from saturated. Decision models and VLAs, although built for low latency, perform poorly, and even the best still scores lower than the top model by more than $630$ Elo points. Finally, current models do not show continual learning across games: their persistent harness artifacts from earlier games do not raise their scores, and games played later in the session do not score higher.

%% file: sections/benchmark.tex
\section{Generalist Gaming Agents}

\begin{figure*}[ht]
\centering
\includegraphics[width=0.7\textwidth]{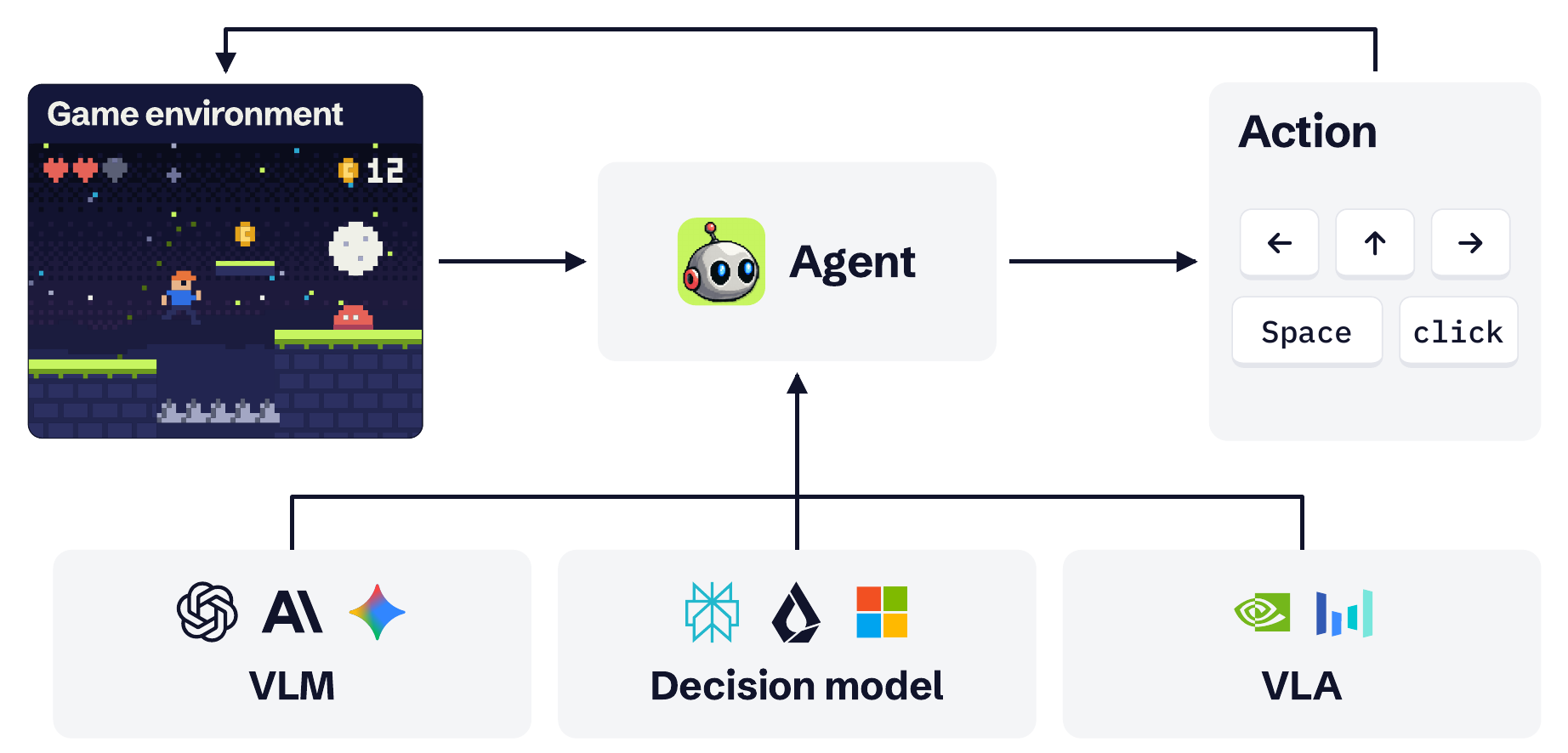}
\caption{Evaluation setup for our benchmark. Each agent receives pixel observations: VLMs play by writing Python code or submitting actions through the interface, decision models output action probabilities at each step, and gaming VLAs output low-level keyboard-and-mouse actions directly or via a gamepad key mapping.}

\label{fig:gga-harness-setup}
\end{figure*}
\benchname operationalizes these four properties across $100$ games spanning more than $10$ genres and supports three model families (VLMs, decision models, and gaming VLAs; Figures~\ref{fig:headline} and~\ref{fig:gga-harness-setup}), keeping evaluation fast and inexpensive per game relative to multi-day RPG benchmarks. Below, we detail our three-stage construction pipeline (Section~\ref{sec:construction}) and the real-time task formulation and continual learning protocol (Section~\ref{sec:formulation}).

\subsection{Construction}
\label{sec:construction}

To ensure that our evaluation contains a diverse set of challenging games, any game must pass three stages to be included in the final benchmark.

\paragraph{Stage I: Automated curation and quality controls.}
We assemble a candidate pool of over $10{,}000$ single-player games playable with a keyboard and mouse. Automated filters and quality controls verify that each candidate launches reliably inside an isolated evaluation sandbox, responds cleanly to standard keyboard and mouse inputs, and runs stably over timed episodes. To guard against training-data contamination, we keep the exact identities and sources of the selected games private.

\paragraph{Stage II: Per-game quality control and evaluation-readiness tuning.}
We prioritize candidates by quality and expected difficulty across 2D and 3D titles, genres, and session lengths, and prepare $324$ games for evaluation (additional candidates can be added through the same pipeline). For each game, we implement an exact scoring function that reads progress directly from internal game state, such as the level reached or in-game score. We then run per-game quality control and tune a scripted reference baseline that uses the visual observations and visible game state to play for $10$ minutes through the same harness as the evaluated agents, establishing a reference score for each game; we keep only games whose scoring function and reference baseline pass validation.

\paragraph{Stage III: Baseline difficulty calibration.}
We first benchmark a range of models on a pilot set to identify top performers, then evaluate those leading models on all $324$ validated games. We normalize each raw score between two anchors: an idle agent that sends no input and the $10$-minute reference baseline. The normalized score is $(s - s_{\mathrm{idle}})/(s_{\mathrm{ref}} - s_{\mathrm{idle}})$, clipped to $[0,1]$, so $0$ means no better than idling and $1$ matches the reference baseline. Using these calibrated baseline difficulties, we select a final suite of $100$ games by taking the hardest games from each of more than $10$ genres, keeping the benchmark challenging and discriminative across play styles.

\subsection{Task Formulation}
\label{sec:formulation}

Each agent plays every game in real time for exactly $10$ minutes once loading completes, so outcomes depend on both action quality and response latency. Pushing a continuous video stream into a language model would quickly overflow its context window, so \benchname organizes real-time play around explicit context engineering. For VLM agents, we use Prime Agent~\citep{karten2026prime}, a programmatic recursive language model (RLM) harness built around a persistent Python kernel (\texttt{python\_repl}), which gives agents pull-based simulator access and real-time control without overwhelming context.

\paragraph{Context engineering and pull-based observation space.}
The primary observation is the raw game screen. VLMs and decision models also receive a concise game summary stating the title, objective, controls, and $10$-minute time limit. Rather than having the simulator push frames into the model at a fixed rate, VLM agents inside Prime Agent call the simulator programmatically on demand. Calling \texttt{observe()} returns a bounded budget of up to eight frames, and frames enter the VLM's visual context only when the agent explicitly calls \texttt{show()} on them. This pull-based design lets agents inspect pixels in Python, manage their observation and action frequency, and avoid context bloat across a $10$-minute run. Decision models instead operate in a low-latency step loop that receives two frames (the current frame and the frame from the previous step), a short state line, and recent actions at each step.

\paragraph{Action space and programmatic control.}
Agents act through a uniform keyboard and mouse interface, with game-specific bindings given in the summary. For VLMs, each action is a sequence of up to $16$ ordered inputs covering key or mouse presses, holds, releases, clicks, pointer moves, and scrolling. Inside Prime Agent's persistent \texttt{python\_repl} kernel, a VLM can submit action sequences directly or write an autonomous Python controller that observes and acts in a tight loop without waiting for model inference between steps. Prime Agent also supports bounded subagent spawning (\texttt{rlm.spawn()}) within the same sandboxed environment. All kernels run in sandboxes with no network access and write access restricted to a local temporary directory. Decision models use a single-step discrete interface of $255$ actions (key presses, holds, releases, scrolling, wait, and pointer clicks over a discretized screen grid). Gaming VLAs output keyboard and mouse actions directly, or gamepad actions mapped to keys.

\paragraph{Continual learning protocol.}
Every VLM plays all $100$ games sequentially to measure whether experience transfers across unfamiliar games. All VLMs and decision models play the $100$ games in the same fixed order, a random permutation drawn once for all runs. Neither conversation context nor Python kernel variables carry over from one game to the next. Instead, after each game finishes, Prime Agent triggers an automated refinement step from Continual Harness~\citep{karten2026continual}, prompting the VLM to distill general cross-game memories, skills, or programs into persistent harness artifacts that remain available across later games. Decision models and gaming VLAs cannot persist harness artifacts across episodes, so they act as memoryless controls with no continual learning across games.

%% file: sections/results.tex
\section{Evaluation}
\subsection{Setup}
We evaluate frontier models across three model families under the real-time context engineering and continual learning protocol defined in Section~\ref{sec:formulation}: vision-language models (VLMs), decision models~\citep{typesafe2026jev}, and gaming vision-language-action models (VLAs)~\citep{magne2026nitrogen,tan2026lumine2opengeneralist}. Across all three families, current models remain far from saturating \benchname.

\paragraph{Vision-language models.}
Each VLM runs inside Prime Agent~\citep{karten2026prime} using the pull-based \texttt{observe()}/\texttt{show()} interface, persistent \texttt{python\_repl} kernel, and post-game Continual Harness refinement described in Section~\ref{sec:formulation}.

\paragraph{Decision models.}
At every step of the direct action loop, each decision model outputs probabilities over the $255$ discrete actions and the harness executes the most likely action. Lower response latency allows decision models to take many more actions per episode than VLMs using only the current and previous frames, without conversation history or persistent harness artifacts.

\paragraph{Gaming vision-language-action models.}
Both gaming VLAs run through minimal adapters. NitroGen~\citep{magne2026nitrogen} receives one frame with no game description and outputs gamepad actions mapped per game to keyboard and mouse inputs, using scripted inputs to pass title screens before NitroGen takes over. Lumine2~\citep{tan2026lumine2opengeneralist} receives five frames per second and outputs keyboard and mouse actions $30$ times per second.
 
\paragraph{Metric.} As the evaluation metric, we use the Elo rating system. For each game in the benchmark, we compare the scores of every pair of models as a head-to-head matchup. Model $A$ beats model $B$ on a game if it reaches a higher score; equal scores count as a draw. We rank models by Elo rather than by the mean normalized score because Elo uses only raw scores and needs no reference baseline, which is hard to set equally well for every game. It also weighs every game equally: on many games all models stay close to zero after normalization and would barely move a mean, while comparing raw scores head-to-head still yields a clear winner on most games. Ratings are calibrated so that an idle agent, which scores $0$ on every game, has an Elo rating of $1000$. We measure uncertainty by computing the $95\%$ bootstrap confidence intervals using $10{,}000$ resamples. Because VLMs play all games in one session and can carry persistent harness artifacts from one game to the next, neighboring games may not be fully independent. We therefore also use a block bootstrap, which redraws blocks of up to $10$ games played one after another instead of single games, and we call one model better than another only if this still holds with these blocks.

\subsection{Results}
Our evaluation answers three questions: (1)~how VLMs, decision models, and gaming VLAs compare, (2)~how models handle real-time play, and (3)~whether models learn continually across games.

\input{files/fig_bar_chart}

\begin{figure}[H]
\centering
\includegraphics{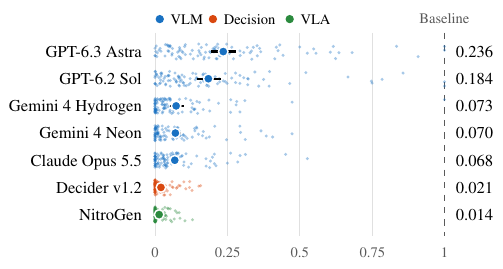}
\caption{Normalized score per game for the top models of each family, with means and 95\% bootstrap confidence intervals.}
\label{fig:normalized}
\end{figure}

\paragraph{How do VLMs, decision models, and gaming VLAs compare?}
Frontier VLMs lead the standings by a wide margin, yet the benchmark remains far from saturated (Figure~\ref{fig:elo}). GPT-6.3 Astra ranks first and wins $94.0\%$ of its head-to-head matchups against the other $29$ models, but reaches an average normalized score of only about one quarter ($0.236$) of the $10$-minute reference baseline (Section~\ref{sec:construction}). Figure~\ref{fig:normalized} shows these scores per game: even GPT-6.3 Astra stays far below the reference baseline on most games. Despite their low latency, decision models and gaming VLAs trail the top VLM by more than $630$ Elo points overall. The strongest decision models reach only the level of small frontier VLMs, while gaming VLAs fall further behind. The best decision model, Decider v1.2, beats the best VLA, NitroGen, on $37\%$ of games and loses on $20\%$, with the rest tied. Both VLAs, NitroGen and Lumine2, fail to score above $0$ on more than $50\%$ of the games.

\paragraph{How do models handle real-time play?}
Real-time play forces a sharp trade-off between reasoning depth, action frequency, and cost (Figure~\ref{fig:pareto}), where spending extra thinking time beyond moderate reasoning often burns wall-clock time without raising scores. Rather than reacting step by step through slow model calls, VLMs handle real-time latency primarily by writing autonomous Python controllers in Prime Agent and spending tokens only to debug or refine controller code. That programmatic workflow also keeps strong performance affordable, while decision models end up less cost-effective overall because their high action frequency accumulates many calls per episode without the adaptability of code-writing VLMs.

\input{files/fig_pareto}

\paragraph{Can models learn continually across games?}
Current models do not yet turn earlier gameplay into higher scores on later games. Although each VLM can persist post-game harness artifacts (memories, skills, or programs) across subsequent games, by the end of the session GPT-6.3 Astra retains only four tips about the code interface, such as the limit of four held keys, and no game strategy. In a controlled test on a $16$-game subset, playing with accumulated harness artifacts did not beat playing each game from scratch, and games played later in the session did not achieve higher scores. Across the full $100$-game runs, scores likewise show no dependence on game order over the fixed random permutation. Decision models act as a memoryless control because they cannot persist harness artifacts across games, and likewise show no order effect. Even when we set up the right context and provide memory for continual learning, models remain fundamentally limited: they do not continually learn across games, which is a fundamental model issue.

%% file: files/fig_bar_chart.tex
\begin{figure}[H]
\centering
\resizebox{\textwidth}{!}{%
\begin{tikzpicture}[
  declare function={Y(\e) = (\e - 1000) / 1120 * 5.8;},
  tick/.style={font=\scriptsize, text=black!70},
  lbl/.style={font=\scriptsize, text=black!85, rotate=48, anchor=east, inner sep=1pt},
  val/.style={font=\tiny, text=black!75, anchor=south, inner sep=1pt}
]

\def\colW{0.54}   %
\def\barW{0.36}   %
\def\nCols{30}    %
\pgfmathsetmacro{\plotW}{(\nCols + 0.6) * \colW}

\foreach \e in {1000, 1200, 1400, 1600, 1800, 2000} {
  \draw[black!10] (0, {Y(\e)}) -- (\plotW, {Y(\e)});
  \draw[black!45] (0, {Y(\e)}) -- (-0.08, {Y(\e)});
  \node[tick, left=3pt] at (0, {Y(\e)}) {\e};
}
\draw[black!55, line width=0.6pt] (0, {Y(2120)}) -- (0, 0) -- (\plotW, 0);
\node[font=\footnotesize, rotate=90] at (-1.05, {Y(1560)}) {Elo rating};

\foreach \name/\elo/\lo/\hi/\col [count=\i from 0] in {
  {GPT-6.3 Astra (M)}/1850/1753/1976/facblue,
  {GPT-6.2 Sol (H)}/1760/1670/1870/facblue,
  {Claude Opus 5.5 (H)}/1456/1393/1528/facblue,
  {Gemini 4 Neon (M)}/1447/1384/1518/facblue,
  {Gemini 4 Hydrogen (H)}/1423/1363/1492/facblue,
  {Kimi K3.1 Pro (H)}/1389/1329/1456/facblue,
  {Gemini 4 Carbon (M)}/1386/1326/1452/facblue,
  {Muse Wonder (H)}/1332/1274/1395/facblue,
  {GPT-6 Luna (H)}/1266/1211/1326/facblue,
  {Muse Ember (H)}/1266/1211/1327/facblue,
  {Qwen4 35B-A3B (H)}/1255/1202/1315/facblue,
  {MiniMax M3.1 Flash (H)}/1250/1197/1309/facblue,
  {DeepSeek V4.1 Flash (H)}/1249/1201/1303/facblue,
  {Claude Sonnet 5.5 (L)}/1246/1196/1304/facblue,
  {GLM-5.3 Flash (L)}/1239/1190/1294/facblue,
  {Inkling 2 Small (L)}/1239/1190/1295/facblue,
  {Claude Haiku 5.5 (H)}/1233/1184/1289/facblue,
  {Decider v1.2}/1212/1164/1265/facorange,
  {Grok 4.7 (H)}/1201/1155/1253/facblue,
  {d1.2-ultra}/1182/1138/1230/facorange,
  {Mistral Large 4.0 (H)}/1160/1117/1208/facblue,
  {Drex Max v1}/1155/1117/1199/facorange,
  {NitroGen}/1155/1114/1201/facgreen,
  {Microsoft-Decision-1.1}/1144/1103/1189/facorange,
  {Lumine2}/1143/1103/1188/facgreen,
  {Mammoth 27B}/1135/1093/1183/facorange,
  {Jev 1.14}/1131/1091/1174/facorange,
  {d1.2}/1117/1081/1159/facorange,
  {Elephant 9B}/1110/1071/1154/facorange,
  {Decider Flash v1.2}/1109/1068/1155/facorange%
} {
  \pgfmathsetmacro{\x}{(\i + 0.8) * \colW}
  \fill[\col!82] ({\x - 0.5*\barW}, 0) rectangle ({\x + 0.5*\barW}, {Y(\elo)});
  \draw[black!70, line width=0.6pt] (\x, {Y(\lo)}) -- (\x, {Y(\hi)});
  \draw[black!70, line width=0.6pt] ({\x - 0.08}, {Y(\lo)}) -- ({\x + 0.08}, {Y(\lo)});
  \draw[black!70, line width=0.6pt] ({\x - 0.08}, {Y(\hi)}) -- ({\x + 0.08}, {Y(\hi)});
  \node[val] at (\x, {Y(\hi) + 0.06}) {\elo};
  \draw[black!65, line width=0.65pt] (\x, 0) -- (\x, -0.24);
  \node[lbl] at (\x, -0.27) {\name};
}

\node[anchor=north east, draw=black!18, fill=white, rounded corners=2.5pt, inner sep=4.5pt, font=\scriptsize] at ({\plotW - 0.15}, {Y(2060)}) {%
  \begin{tabular}{@{}l@{}}
    \tikz[baseline=-1.5pt]{\fill[facblue!82, rounded corners=0pt](0,0)rectangle(0.24,0.14);}\; Frontier VLM\\[2pt]
    \tikz[baseline=-1.5pt]{\fill[facorange!82, rounded corners=0pt](0,0)rectangle(0.24,0.14);}\; Decision model\\[2pt]
    \tikz[baseline=-1.5pt]{\fill[facgreen!82, rounded corners=0pt](0,0)rectangle(0.24,0.14);}\; Gaming VLA\\[3pt]
    \noalign{{\color{black!18}\hrule}\vspace{3pt}}
    \textcolor{black!75}{Reasoning level:}\\
    \textcolor{black!75}{(H) high, (M) medium, (L) low}
  \end{tabular}};
\end{tikzpicture}%
}
\caption{Elo ratings across the 100 games with error bars showing 95\% bootstrap confidence intervals.}
\label{fig:elo}
\end{figure}

%% file: files/fig_pareto.tex
\begin{figure}[H]
\centering
\resizebox{1\textwidth}{!}{%
\begin{tikzpicture}[
  declare function={
    X(\c) = (log10(10.5) - log10(\c)) / (log10(10.5) - log10(0.02)) * 12.2;
    Y(\e) = (\e - 1000) / 1000 * 5.6;
  },
  >={Stealth[length=3.5pt,width=2.8pt]},
  tick/.style={font=\scriptsize, text=black!70},
  pareto label/.style={font=\scriptsize\bfseries, text=facblue!90!black, inner sep=2pt},
  model label/.style={font=\scriptsize, text=black!65, inner sep=2pt}
]

\foreach \e in {1000, 1200, 1400, 1600, 1800, 2000} {
  \draw[black!10] (0, {Y(\e)}) -- (12.2, {Y(\e)});
  \draw[black!45] (0, {Y(\e)}) -- (-0.08, {Y(\e)});
  \node[tick, left=3pt] at (0, {Y(\e)}) {\e};
}
\foreach \c/\lbl in {10/\$10, 5/\$5, 2/\$2, 1/\$1, 0.50/\$0.50,
                     0.25/\$0.25, 0.10/\$0.10, 0.03/\$0.03} {
  \draw[black!7] ({X(\c)}, 0) -- ({X(\c)}, 5.6);
  \draw[black!45] ({X(\c)}, 0) -- ({X(\c)}, -0.08);
  \node[tick, below=3pt] at ({X(\c)}, 0) {\lbl};
}
\draw[black!55, line width=0.6pt] (0, 5.6) -- (0, 0) -- (12.2, 0);
\node[font=\footnotesize] at (6.1, -0.68) {Average API cost per game (US\$, log scale, high to low)};
\node[font=\footnotesize, rotate=90] at (-1.05, 2.8) {Elo rating};

\fill[facblue!6]
  ({X(9.5163)}, 0) -- ({X(9.5163)}, {Y(1850.2)}) -- ({X(2.8398)}, {Y(1759.9)}) -- ({X(1.9404)}, {Y(1455.5)}) -- ({X(0.9990)}, {Y(1447.4)}) -- ({X(0.0772)}, {Y(1266.3)}) -- ({X(0.0348)}, {Y(1265.9)})
  -- ({X(0.0348)}, 0) -- cycle;
\draw[facblue, line width=1.2pt]
  ({X(9.5163)}, {Y(1850.2)}) -- ({X(2.8398)}, {Y(1759.9)}) -- ({X(1.9404)}, {Y(1455.5)}) -- ({X(0.9990)}, {Y(1447.4)}) -- ({X(0.0772)}, {Y(1266.3)}) -- ({X(0.0348)}, {Y(1265.9)});

\foreach \c/\e in {
  0.6769/1130.9, 0.5810/1134.7, 0.2388/1110.5, 0.2373/1155.2,
  0.2050/1182.1, 0.1878/1144.5, 0.0976/1117.3, 0.0935/1211.9,
  0.0822/1108.6
} {
  \filldraw[fill=facorange!85, draw=white, line width=0.4pt, shift={({X(\c)}, {Y(\e)})}]
    (0,2.5pt) -- (2.5pt,0) -- (0,-2.5pt) -- (-2.5pt,0) -- cycle;
}

\foreach \c/\e/\pos/\dy/\name in {
  1.8567/1388.8/left/0pt/Kimi K3.1 Pro (H),
  1.6678/1385.5/below left/0pt/Gemini 4 Carbon (M),
  1.4710/1201.3/below/0pt/Grok 4.7 (H),
  1.1971/1332.2/below left/0pt/Muse Wonder (H),
  1.0938/1423.3/below right/-6pt/Gemini 4 Hydrogen (H),
  0.4319/1246.2/above/0pt/Claude Sonnet 5.5 (L),
  0.2653/1239.1/right/0pt/,
  0.2462/1159.5/right/0pt/,
  0.1894/1250.4/right/0pt/,
  0.1397/1239.5/right/0pt/,
  0.1083/1232.9/right/0pt/,
  0.1052/1249.0/right/0pt/,
  0.0712/1255.3/right/0pt/
} {
  \filldraw[fill=black!48, draw=white, line width=0.4pt] ({X(\c)}, {Y(\e)}) circle (2.1pt)
    node[model label, \pos=3pt, yshift=\dy] {\name};
}

\foreach \c/\e/\pos/\name in {
  9.5163/1850.2/above right/GPT-6.3 Astra (M),
  2.8398/1759.9/above right/GPT-6.2 Sol (H),
  1.9404/1455.5/above left/Claude Opus 5.5 (H),
  0.9990/1447.4/above right/Gemini 4 Neon (M),
  0.0772/1266.3/above/GPT-6 Luna (H),
  0.0348/1265.9/below/Muse Ember (H)
} {
  \filldraw[fill=facblue, draw=white, line width=0.8pt] ({X(\c)}, {Y(\e)}) circle (3.0pt)
    node[pareto label, \pos=3pt] {\name};
}

\node[anchor=north east, draw=black!18, fill=white, rounded corners=2.5pt, inner sep=4pt, font=\scriptsize] at (12.0, 5.45) {%
  \begin{tabular}{@{}l@{}}
    \tikz[baseline=-2.5pt]{\draw[facblue, line width=1.1pt](-0.18,0)--(0.18,0);\filldraw[fill=facblue,draw=white,line width=0.5pt](0,0)circle(2.4pt);}\; Pareto frontier\\[2pt]
    \tikz[baseline=-2.5pt]{\filldraw[fill=black!48,draw=white,line width=0.3pt](0,0)circle(2.1pt);}\; Frontier VLM\\[2pt]
    \tikz[baseline=-2.5pt]{\filldraw[fill=facorange!85,draw=white,line width=0.3pt,rounded corners=0pt](0,2.7pt)--(2.7pt,0)--(0,-2.7pt)--(-2.7pt,0)--cycle;}\; Decision model
  \end{tabular}};
\node[font=\scriptsize\bfseries, text=black!50, anchor=north east] at (9.1, 5.40) {cheaper $\rightarrow$, better $\uparrow$};
\end{tikzpicture}%
}
\caption{Pareto frontier of models across the 100 games against average API cost per game (US\$, log scale). The two VLAs run on local GPUs and have no API cost, so they are not shown.}
\label{fig:pareto}
\end{figure}
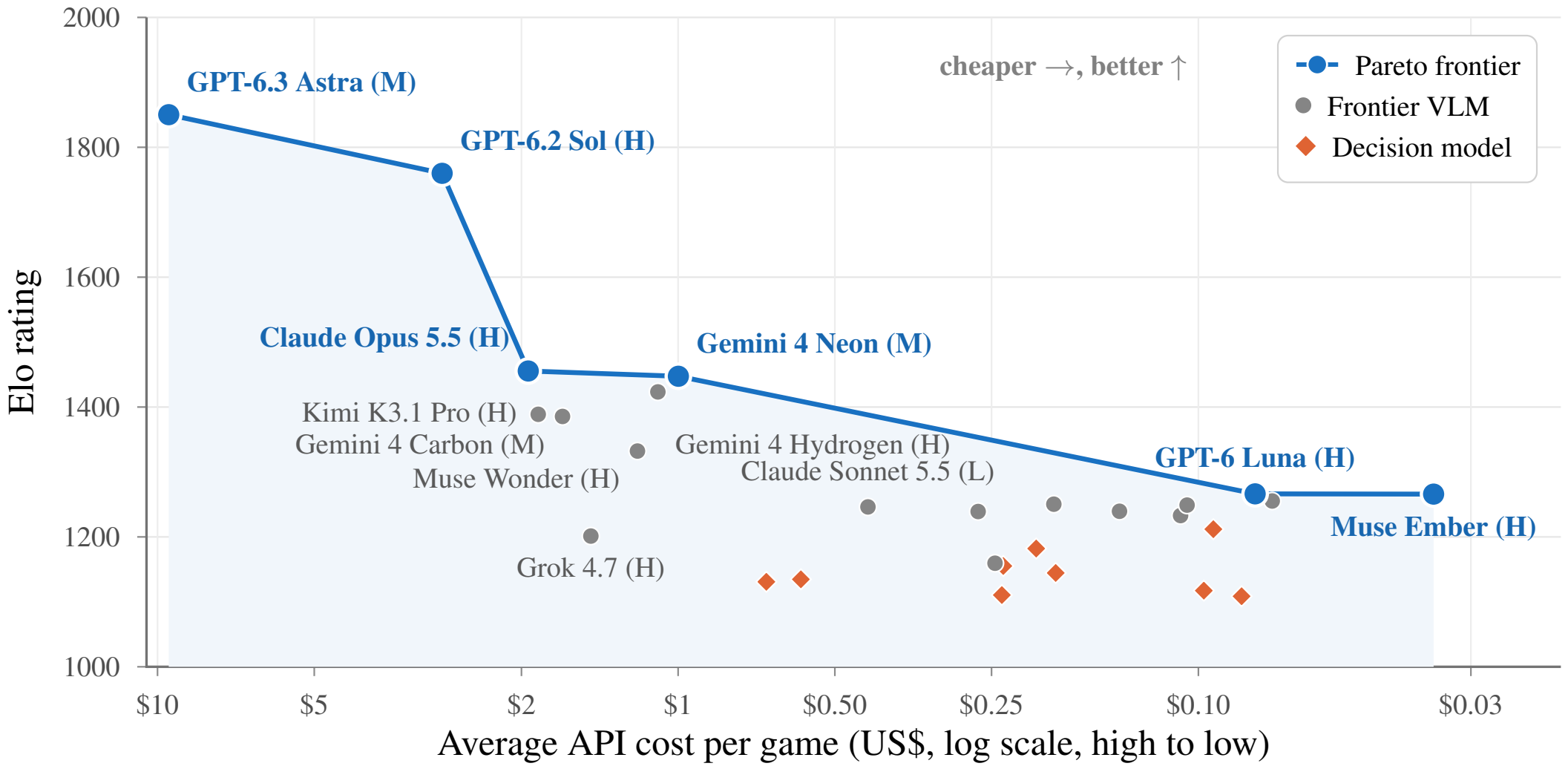

%% file: sections/related_work.tex
\section{Related Work}
\label{sec:related}

\paragraph{Agentic and real-time benchmarks.}
Standard agent benchmarks across desktop, coding, and tool-use domains pause the environment while the model reasons, removing latency as a factor in task performance~\citep{yehudai2026survey,xie2024osworld,jimenez2024swebench,mialon2024gaia}.
Recent asynchronous and live-clock benchmarks add time pressure through dynamic environments, evolving text states, and real-time interactive tasks~\citep{froger2026gaia2,pan2026world,tang2026realtimebench,wen2026realtime}.
Unlike Gaia2~\citep{froger2026gaia2}, which relies on structured tool calls, or benchmarks built on text and simplified interactive state~\citep{pan2026world,tang2026realtimebench,wen2026realtime}, \benchname requires continuous pixel perception and keyboard-and-mouse control under an unpaused clock, allowing models to either submit direct actions or write code through Prime Agent~\citep{karten2026prime}.

\paragraph{Game benchmarks.}
Classical and domain-specific game platforms such as the Arcade Learning Environment, Universe, MineRL, and FightLadder targeted per-game reinforcement learning training rather than zero-shot foundation-model evaluation~\citep{bellemare2013arcade,openai2016universe,guss2019minerl,li2024fightladder}.
Recent foundation-model game benchmarks either run turn-based or pause during inference~\citep{park2025orak,paglieri2025balrog,ouyang2026gameworld,ying2026aigamestore,varghese2026playsuite,arcagi3}, test only a single domain or small suites of popular or synthetic games~\citep{zhang2026gamedojo,karten2026pokeagent,wang2026roar,wen2026realtime}, or approximate progress via noisy screenshot matching and model judges~\citep{zhang2025videogamebench,varghese2026playsuite}.
Even broader multi-genre suites such as ORAK~\citep{park2025orak} rely on public titles and include long-horizon games that take days to run.
By contrast, \benchname evaluates agents across $100$ private human-made games spanning more than $10$ genres in $10$-minute real-time episodes with exact internal game-state scoring.

\paragraph{Continual learning for agents.}
Continual learning originally studied catastrophic forgetting under sequential parameter updates~\citep{kirkpatrick2017ewc}.
Recent benchmarks for language agents shift focus to non-parametric adaptation and memory across sequential tasks in text, interactive, and stateful environments~\citep{zheng2025lifelongagentbench,hu2026memoryagentbench,li2026learn2play,asawa2026clbench}.
Prior multi-game benchmarks reset agents between games and leave cross-game transfer unmeasured~\citep{park2025orak,zhang2025videogamebench,ouyang2026gameworld,varghese2026playsuite,zhang2026gamedojo}.
In contrast, \benchname runs all $100$ real-time games sequentially inside one session and tests whether agents transfer experience across unfamiliar games through persistent harness artifacts~\citep{karten2026continual} without updating model weights.

%% file: sections/summary.tex
\section{Conclusion}
We introduced \benchname, a benchmark of $100$ video games from many genres, in which agents must perceive, reason, and act in real time and learn from one game to the next.
The benchmark is far from solved: the strongest model, GPT-6.3 Astra, wins $94.0\%$ of head-to-head comparisons but averages only $0.24$ of the reference score.
The best decision models perform about as well as small frontier VLMs, while the two gaming VLAs make little progress.
Current models also do not yet use earlier games to improve their scores.
An easier public demonstration competition of \benchname is currently running on Kaggle using a completely separate set of games that does not overlap with the $100$ benchmark games reported here, keeping the evaluation suite private while enabling community participation.